\def\arxivversion{1}

\documentclass{article}

\usepackage{microtype}
\usepackage{graphicx}
\usepackage{subcaption}
\usepackage{booktabs}
\usepackage{hyperref}

\ifdefined\arxivversion
  \usepackage[preprint]{icml2026}
\else
  \usepackage{icml2026}
\fi

\usepackage{amsmath}
\usepackage{amssymb}
\usepackage{mathtools}
\usepackage{amsthm}
\usepackage[capitalize,noabbrev]{cleveref}

\theoremstyle{plain}
\newtheorem{theorem}{Theorem}[section]
\newtheorem{proposition}[theorem]{Proposition}

\theoremstyle{definition}

\theoremstyle{remark}

\newcommand{\ltlG}{\mathsf{G}}
\newcommand{\ltlF}{\mathsf{F}}
\newcommand{\ltlX}{\mathsf{X}}
\newcommand{\ltlU}{\mathsf{U}}
\newcommand{\ltlW}{\mathsf{W}}

\newcommand{\lang}{\mathcal{L}}

\icmltitlerunning{Ambiguity Is Not Difficulty: Benchmarking Ambiguous NL-to-LTL Translation}

\begin{document}

\twocolumn[
  \icmltitle{Ambiguity Is Not Difficulty: Benchmarking Ambiguous\\
    Natural-Language-to-LTL Translation}

  \icmlsetsymbol{equal}{*}

  \ifdefined\arxivversion
  \begin{icmlauthorlist}
    \icmlauthor{Lawrence Liu}{}\qquad\icmlauthor{Zhiyu Ni}{}\par\vskip 4pt
    University of California, Berkeley\par\vskip 2pt
    {\small\texttt{\{lawrence\_liu, zhiyuni\}@berkeley.edu}}
  \end{icmlauthorlist}
  \else
  \begin{icmlauthorlist}
    \icmlauthor{Anonymous Author}{anon}
  \end{icmlauthorlist}

  \icmlaffiliation{anon}{Anonymous Institution}
  \icmlcorrespondingauthor{Anonymous Author}{anon@example.com}
  \fi
  \icmlkeywords{Autoformalization, Linear Temporal Logic, Ambiguity, Benchmark, Large Language Models}

  \vskip 0.3in
]

\ifdefined\arxivversion
\makeatletter
\global\icml@noticeprintedtrue
{\let\thefootnote\relax\footnotetext{\hspace*{-\footnotesep}\Notice@String}}
\makeatother
\else
\printAffiliationsAndNotice{}
\fi

\begin{abstract}
A verifier can check a system against a formal specification, but it cannot check that the specification says what its author meant.
We study this gap in natural-language-to-LTL translation, where one English requirement often admits several valid formulas and a model silently picks one.
The usual remedy, sampling several translations and flagging disagreement, does not work, because outputs also disagree when a requirement is clear but hard to translate.
In 9,150 sampled translations from five models, self-consistency flags 42.9\% of difficult clear requirements, nearly as many as difficult ambiguous ones (48.1\%), and misses 74.7\% of easy ambiguous ones.
We introduce a benchmark of 97 ambiguous requirements with 294 judge-voted readings, each paired with a Spot-verified unambiguous rewrite, so that recognizing ambiguity is scored separately from translating.
Six models translate the clear rewrites well (85.8\%--98.6\%), yet none lists every reading of an ambiguous requirement more than 30.3\% of the time, and four of them recognize a run on which the readings disagree less than 35\% of the time.
Fine-tuning three open model families on domain-disjoint data raises this recognition rate from under 3\% to 88.3\%--89.3\%.
We also describe a clarification loop that settles the intended reading by asking the user about concrete runs instead of formulas.
\ifdefined\arxivversion
Data: \url{https://huggingface.co/datasets/zyni2001/ambiguity-in-nl2ltl}. Code: \url{https://github.com/murpyl/ambiguity-in-nl2tl}.
\fi
\end{abstract}

\begin{figure}[t]
  \centering
  \includegraphics[width=\columnwidth]{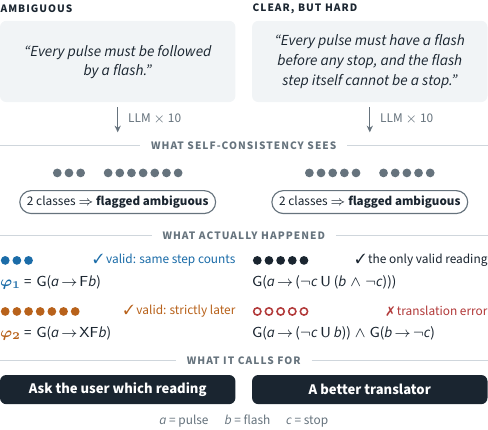}
  \caption{\textbf{The same symptom has two causes.} Sampling ten translations of an ambiguous requirement and of a clear but difficult one yields two semantic classes in both cases, so self-consistency flags both as ambiguous. Only the first has two valid readings; the second has one correct formula and one translation error. The two cases call for different remedies. Dots are ten actual samples from one model in the v1 study (\cref{sec:v1-study}).}
  \label{fig:motivation}
\end{figure}

\section{Introduction}
\label{sec:intro}

Formal verification checks a system against a specification.
It cannot check the specification against what its author meant.
That step, turning a natural-language requirement into a formula, is increasingly done by language models, and nothing downstream audits it.
Consider the requirement ``\emph{Every pulse must be followed by a flash}'' over propositions $a$ (pulse) and $b$ (flash) in Linear Temporal Logic (LTL) \citep{pnueli1977temporal}.
If a flash at the same step counts, the requirement is $\ltlG(a \to \ltlF b)$; if the flash must come strictly later, it is $\ltlG(a \to \ltlX \ltlF b)$.
Both readings are reasonable.
A translator that returns one of them has made a choice the user never saw, and the result passes every syntax check and model check.

A common way to detect such cases is to sample several translations and flag the input when they disagree \citep{kuhn2023semantic,manakul2023selfcheckgpt}.
But translations disagree for two different reasons.
The requirement may be \emph{ambiguous}, so that several formulas are defensible, or it may be clear but \emph{difficult}, so that the model makes errors.
\Cref{fig:motivation} shows one real instance of each: ten samples of the pulse--flash requirement split into its two valid readings, and ten samples of a clear but difficult rewrite split into the correct formula and one recurring error.
Counting semantic classes cannot tell the two apart.
The distinction matters because the remedies differ (\cref{tab:four-classes}).
A clear but difficult requirement needs a better translator, whereas an ambiguous one has to be detected and put back to the user.
Training for single-formula accuracy on ambiguous inputs rewards one arbitrary reading.

\begin{table}[t]
\caption{Ambiguity and translation difficulty define four regimes with different error profiles and training roles.}
\label{tab:four-classes}
\centering
\small
\begin{tabular}{@{}p{1.55cm}p{2.6cm}p{3.05cm}@{}}
\toprule
 & \textbf{Clear} & \textbf{Ambiguous} \\
\midrule
\textbf{Easy} & One reading; low diversity.\newline \emph{Role:} control. & Multiple readings; often collapses to one reading.\newline \emph{Role:} train detection. \\
\addlinespace[4pt]
\textbf{Difficult} & One reading; diverse outputs from errors.\newline \emph{Role:} train translation accuracy. & Multiple readings; diversity from both causes.\newline \emph{Role:} train detection \& enumeration. \\
\bottomrule
\end{tabular}
\end{table}

Existing NL-to-LTL benchmarks assign one gold formula per sentence, and ambiguity-aware parsing benchmarks target SQL or question answering.
We make four contributions.
\begin{enumerate}
  \item \textbf{Evidence that diversity confounds ambiguity with difficulty (\cref{sec:v1-study}).} In 9,150 sampled translations from five models on 59 matched ambiguous--clear pairs (183 statements), grouped by exact Spot equivalence \citep{duret2022spot}, self-consistency flags 42.9\% of difficult clear inputs against 48.1\% of difficult ambiguous inputs and misses 74.7\% of easy ambiguous inputs. On the hardest items, 75\% of the entropy comes from errors.
  \item \textbf{A benchmark with multi-reading keys (\cref{sec:benchmark}).} We define ambiguity through relations between the behavior sets of readings and build 97 ambiguous items (878 blind questions). Creator, judge, and evaluated models do not overlap, every reading has a Spot-verified clear rewrite, and three tasks (\texttt{translate}, \texttt{enumerate}, \texttt{traces}) score translation and ambiguity recognition separately.
  \item \textbf{The \texttt{depends} rate and trace-based clarification (\cref{sec:method,sec:results}).} We measure ambiguity recognition by whether a model answers \texttt{depends} on a run that Spot proves the readings disagree on, and we give a clarification loop that asks a user about such runs until one reading remains. Six models reach 85.8\%--98.6\% on clear translation, 2.3\%--85.5\% on \texttt{depends}, and 6.5\%--30.3\% on exact enumeration.
  \item \textbf{Fine-tuning (\cref{sec:finetune}).} On a 223-item split from 12 domains disjoint from the benchmark, LoRA SFT followed by GRPO with a Spot-computed reward lifts three model families to 88.3\%--89.3\% \texttt{depends} accuracy (89.7\%--91.6\% balanced) in 22--30 output tokens, and GRPO improves on SFT out of distribution in every family.
\end{enumerate}

\section{Related Work}
\label{sec:related}

Four lines of work are closest to ours (\cref{tab:related}).

\begin{table*}[t]
\caption{Positioning relative to four lines of prior work. Exact Spot equivalence and controlled judge-verified clear rewrites let us separate valid alternative readings from translation errors in temporal logic.}
\label{tab:related}
\centering
\small
\begin{tabular}{@{}p{3.0cm}p{4.1cm}p{4.3cm}p{4.1cm}@{}}
\toprule
\textbf{Research line} & \textbf{Representative work} & \textbf{What it provides} & \textbf{What is missing} \\
\midrule
NL-to-LTL benchmarks & Little Tricky Logic; NLTLBench; VLTL-Bench & Exact Spot equivalence scoring; formula-first hard datasets & Single gold formula per sentence; ambiguity absent \\
Interactive TL disambiguation & \texttt{nl2spec} \citep{cosler2023nl2spec}; SYNTHTL & Subformula repair or oracle interaction with users & Methods only; ambiguity detection never benchmarked \\
Ambiguity-aware parsing & AMBROSIA \citep{saparina2024ambrosia}; SpecBridge \citep{xu2026specbridge} & Matched explicit readings; executable SQL/QA evidence & Database/QA domains, not infinite-trace temporal logic \\
Output diversity as a signal & Semantic entropy \citep{kuhn2023semantic,farquhar2024detecting}; \citet{shi2025ambiguity}; \citet{tang2026clarification} & Disagreement signals uncertainty or input ambiguity & Valid readings and translation errors mix in one scalar \\
\midrule
\textbf{Ours} & \textbf{Ambiguity-in-NL2LTL} & \multicolumn{2}{p{8.6cm}}{Judge-voted multi-reading LTL keys with Spot-verified clear rewrites, non-overlapping roles, exact semantic accounting of diversity, \texttt{depends} detection metric, and Spot-trace clarification.} \\
\bottomrule
\end{tabular}
\end{table*}

\paragraph{NL-to-LTL benchmarks and interactive translation.}
Recent NL-to-LTL benchmarks score by exact automaton equivalence with Spot \citep{duret2022spot}, fix the proposition vocabulary, and author formulas before sentences to avoid surface patterns.
They assign one gold formula per sentence, so an alternative reading counts as an error.
Interactive systems such as \texttt{nl2spec} \citep{cosler2023nl2spec} map subformulas back to English fragments so that experts can repair a translation, and \citet{fushimi2026structural} preserve structural scope alternatives in Signal Temporal Logic via CCG parses.
Neither line provides a benchmark that measures whether models detect or enumerate ambiguity.

\paragraph{Autoformalization reliability.}
Draft-and-Prune \citep{ni2026draftprune} drafts several plans and prunes contradictory or ambiguous formalizations at inference time, \citet{ni2026agentified} benchmark a first-order-logic autoformalization agent under an assessor agent that records structured failure types, and ACIES \citep{xiao2026acies} translates natural-language requirements for cyber-physical systems into temporal-logic contracts for control synthesis.
These works ask whether a formalization is faithful and usable.
None builds a multi-reading key or measures whether a model recognizes that a requirement has several valid readings.

\paragraph{Ambiguity-aware semantic parsing.}
In text-to-SQL and QA, AMBROSIA \citep{saparina2024ambrosia} pairs ambiguous questions with explicit interpretations and executable SQL, \citet{saparina2025disambiguate} generate interpretations before parsing to counter model preference for a single reading, and SpecBridge \citep{xu2026specbridge} tests matched open-choice requests against explicit rewrites.
LTL differs: SQL execution tests one finite database instance, whereas Spot decides equivalence over \emph{all} infinite traces ($\omega$-words) and can synthesize a trace that separates two formulas.

\paragraph{Uncertainty estimation and output diversity.}
Semantic entropy \citep{kuhn2023semantic,farquhar2024detecting} groups generations by meaning to detect confabulations, and its authors note that consistent errors yield zero entropy.
\citet{hou2024decomposing} decompose uncertainty via input clarifications, \citet{shi2025ambiguity} filter answer frequencies to prevent wrong answers from inflating entropy in QA, \citet{nahum2026answers} cluster generated interpretations directly, and \citet{tang2026clarification} test round-trip recovery via clarifications.
\citet{tomov2026illusion} show that identical predictive distributions can arise from different underlying truth distributions under ambiguity.
In LTL, exact equivalence lets us split sampled diversity into accepted readings and errors without clustering natural language.

\section{Separating Ambiguity from Translation Difficulty}
\label{sec:v1-study}

\begin{figure*}[t]
  \centering
  \includegraphics[width=0.8\textwidth]{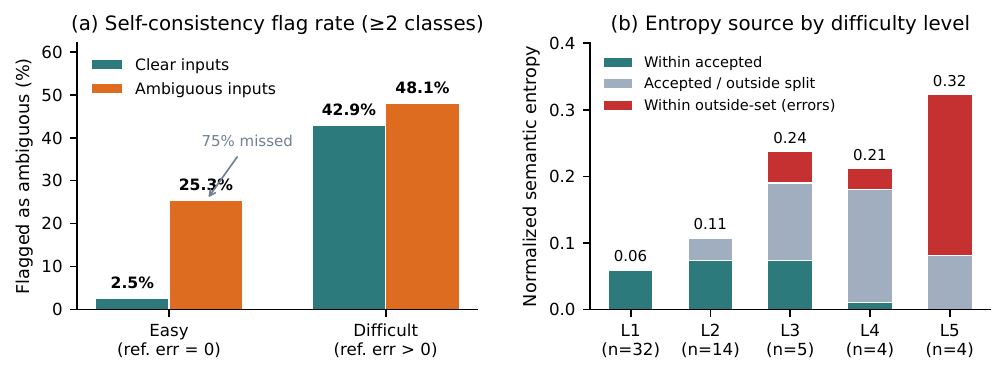}
  \caption{\textbf{Why self-consistency conflates ambiguity with difficulty} (v1 study: 5 models $\times$ 183 statements $\times$ 10 draws = 9,150 draws). \textbf{(a)} Flag rate ($\ge 2$ distinct LTL classes in 10 runs): difficult clear inputs are flagged almost as often as difficult ambiguous inputs (42.9\% vs.\ 48.1\%), while 74.7\% of easy ambiguous inputs collapse to one class and are missed. \textbf{(b)} Exact entropy chain-rule decomposition across ambiguous difficulty levels (L1 easiest to L5 hardest): at L5, diversity within out-of-set errors accounts for 75\% of total entropy (0.242 / 0.323) and diversity within accepted readings drops to zero.}
  \label{fig:self-consistency}
\end{figure*}

\subsection{Behavior-Set Formalization of Ambiguity}
\label{sec:formal-def}

Let $\mathcal{P}$ be a finite set of atomic propositions.
An infinite execution trace is an $\omega$-word $\pi \in (2^{\mathcal{P}})^\omega$, and every LTL formula $\varphi$ over $\mathcal{P}$ denotes its accepted behavior set (its $\omega$-language) $\lang(\varphi) = \{\pi \in (2^{\mathcal{P}})^\omega : \pi \models \varphi\}$.
Given a natural-language requirement $s$ over $\mathcal{P}$, let $\Phi^*(s) = \{\varphi_1, \dots, \varphi_k\}$ be the set of semantically distinct, defensible LTL readings of $s$.
We say $s$ is \emph{clear} if $|\Phi^*(s)| = 1$ and \emph{ambiguous} if $|\Phi^*(s)| \ge 2$.

Behavior-set inclusion orders the readings.
For any distinct pair $\varphi_i, \varphi_j \in \Phi^*(s)$, exactly one of three relations holds:
\begin{itemize}
  \item \textbf{Strict implication (stronger / weaker):} $\lang(\varphi_i) \subsetneq \lang(\varphi_j)$ (so $\varphi_i$ is a concretization and $\varphi_j$ an abstraction), or symmetrically $\lang(\varphi_j) \subsetneq \lang(\varphi_i)$.
  \item \textbf{Incomparable (overlapping):} $\lang(\varphi_i) \setminus \lang(\varphi_j) \neq \emptyset$, $\lang(\varphi_j) \setminus \lang(\varphi_i) \neq \emptyset$, and $\lang(\varphi_i) \cap \lang(\varphi_j) \neq \emptyset$.
  \item \textbf{Disjoint (contradictory):} $\lang(\varphi_i) \cap \lang(\varphi_j) = \emptyset$.
\end{itemize}
The difference between strict implication and incomparability matters for scoring.
When one reading is strictly weaker than another (e.g., $\ltlG(a \to \ltlF b)$ is weaker than $\ltlG(a \to \ltlX \ltlF b)$), a model can score under ``match any gold'' by always giving the looser reading.
Incomparable pairs are the sharpest case, since neither reading subsumes the other.
For any non-equivalent pair $(\varphi_i, \varphi_j)$, Spot decides the relation by automaton emptiness checks and returns a lasso-shaped \emph{splitting trace} $\pi \in \lang(\varphi_i) \triangle \lang(\varphi_j)$ on which the two readings disagree.

\subsection{Empirical Evidence: Diversity Confounds Ambiguity with Difficulty}
\label{sec:v1-empirical}

Before building the benchmark, we ran an exploratory self-consistency study on an earlier corpus (v1): 59 matched ambiguous--clear pairs, comprising 59 ambiguous statements and 124 clear semantic-group representatives (183 statements across 8 ambiguity families).
Five models (\texttt{Claude Haiku 5.5}, \texttt{DeepSeek V4.1 Flash}, \texttt{Gemini 3.8 Flash}, \texttt{GPT-5.6 Luna}, and \texttt{Qwen 3.8 Flash}) translated each statement 10 times at temperature 1.0, yielding 9,150 draws.
We group parseable draws into exact Spot equivalence classes.
To label a pair easy or difficult for a target model, we use the \emph{other four models'} error rate on its clear rewrites: zero error is easy (162 model--pair comparisons across 38 pairs) and positive error is difficult (133 comparisons).

Three findings shape the benchmark design (\cref{fig:motivation} shows one difficult clear input and one ambiguous input from this study):
\begin{enumerate}
  \item \textbf{Ambiguity raises diversity even on easy inputs, but self-consistency fails as a detector.} Every model produces more semantic classes on ambiguous inputs than on their matched clear rewrites (+0.172 to +0.503 paired class difference; \cref{tab:v1-models} in \cref{app:v1}). On easy pairs (zero reference error), ambiguous inputs still show +0.312 excess classes (+0.148 accepted, +0.164 outside-set). Yet \cref{fig:self-consistency}(a) shows that flagging $\ge 2$ distinct formulas flags 42.9\% of \emph{difficult clear} inputs (nearly matching the 48.1\% rate on difficult ambiguous inputs; mean classes 1.60 vs.\ 1.71) while missing 74.7\% of \emph{easy ambiguous} inputs (mean classes 1.33 vs.\ 1.03 for easy clear).
  \item \textbf{High semantic entropy is dominated by errors.} Partitioning parsed classes into accepted readings ($A$) and out-of-set formulas ($O$), the entropy chain rule decomposes normalized semantic entropy into within-$A$, within-$O$, and the $A/O$ split. \cref{fig:self-consistency}(b) shows that as ambiguous-item difficulty rises from Level 1 to Level 5, total entropy increases from 0.059 to 0.323, but within-accepted entropy falls to 0.000 while within-outside-set entropy reaches 0.242 (75\% of total).
  \item \textbf{Supervised diversity features help only modestly and raise false positives on hard clear inputs.} Under leave-one-family-out class-balanced logistic regression with no gold formulas at inference, output-diversity features alone achieve 0.710 AUROC (0.561 AP) versus 0.768 AUROC (0.518 AP) for a wording/length baseline, improving to 0.806 AUROC (0.702 AP) when combined. At a fixed 0.5 cutoff, however, adding diversity features \emph{increases} false positives on difficult clear inputs from 10/57 to 15/57 while reducing them on easy clear inputs from 17/67 to 13/67.
\end{enumerate}

Because the v1 key was built by the same five models it evaluated, these results are exploratory.
They motivate a benchmark with an independent key that scores ambiguity recognition directly instead of through output entropy.

\section{The Ambiguity-in-NL2LTL Benchmark}
\label{sec:benchmark}

\begin{figure*}[t]
  \centering
  \includegraphics[width=\textwidth]{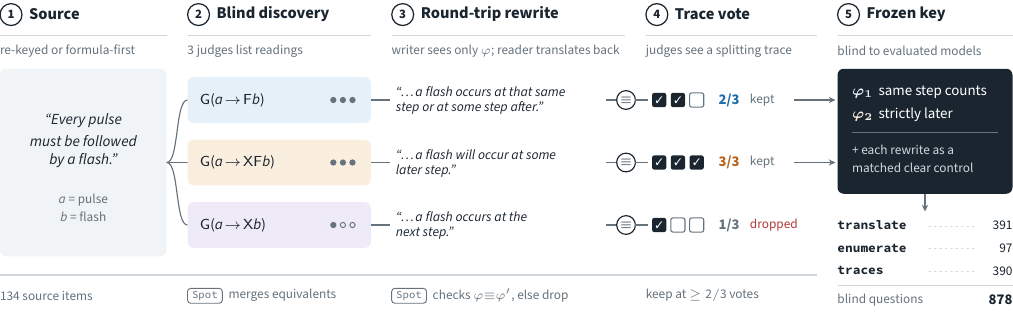}
  \caption{\textbf{Keying one benchmark item.} The actual record of the pulse--flash item. Three judges blindly propose readings (filled dots mark which judges proposed each formula), and Spot merges equivalent ones. Each candidate is rewritten as a clear sentence by one judge and translated back by another, and Spot checks that the round trip is equivalent. Judges then vote with a splitting trace in view. Readings with at least two of three votes enter the frozen key, and their rewrites become matched clear controls. The key generates the three blind tasks.}
  \label{fig:pipeline}
\end{figure*}

\subsection{Non-Overlapping Roles and Keying Pipeline}
\label{sec:pipeline}

To prevent answer-key leakage and self-preference bias, we enforce strict separation across three model roles:
\begin{itemize}
  \item \textbf{Creators} author candidate items (formulas and ambiguous sentences). When a frontier model serves as a creator, creators rotate and each model is evaluated \emph{only} on items written by other creators.
  \item \textbf{Judges} discover, rewrite, and vote on the answer key. We use three judges from vendors distinct from our primary frontier evaluated models: \texttt{google/gemini-4-argon}, \texttt{meta/muse-spark-1.3}, and \texttt{deepseek/deepseek-v4-pro}. Judges are never evaluated on the benchmark.
  \item \textbf{Evaluated models} only see frozen blind prompts with fixed proposition tables and no access to keys or rewrites.
\end{itemize}

Every item, whether re-keyed from v1 or newly authored, passes through five stages. \Cref{fig:pipeline} traces the pulse--flash item through all of them:
\begin{enumerate}
  \item \textbf{Sources \& formula-first authoring.} We combine 59 v1 retained items, 35 v1 unified items, and 40 newly authored formula-first items (\texttt{created}). For \texttt{created} items, creators first pick 2--3 ambiguity types (\texttt{until\_end}, \texttt{followed\_by}, \texttt{scope}, \texttt{first\_occurrence}) over 6--8 fixed domain propositions, write 2--3 LTL formulas that Spot verifies are satisfiable, non-valid, and pairwise \emph{incomparable}, and only then write a single English sentence fitting all readings (\cref{app:creation}).
  \item \textbf{Blind discovery \& Spot merge.} Each judge independently reads only the sentence and propositions and lists every valid LTL reading. Spot merges semantically equivalent formulas across all three judges and the seed readings into a deduplicated candidate pool. For the pulse--flash item the pool holds three candidates: $\ltlG(a \to \ltlF b)$ and $\ltlG(a \to \ltlX \ltlF b)$, each proposed by all three judges, and $\ltlG(a \to \ltlX b)$, proposed by one.
  \item \textbf{Spot-verified round-trip clear rewrites.} For each candidate formula $\varphi$, a writer judge sees \emph{only} $\varphi$ and writes one unambiguous English sentence. A different reader judge (not the writer, and not a proposer of $\varphi$ when possible) translates that sentence back into LTL blind. Spot must confirm exact semantic equivalence. Failures retry once with a new writer/reader pair; a second failure drops the candidate before voting.
  \item \textbf{Trace-assisted judge vote.} Each judge rates every surviving candidate while shown the original ambiguous sentence, the candidate LTL, its verified clear rewrite, and a Spot splitting trace distinguishing it from another candidate. A reading is kept with $\ge 2/3$ votes; an item is kept if $\ge 2$ readings survive. In the example, $\ltlG(a \to \ltlF b)$ and $\ltlG(a \to \ltlX \ltlF b)$ are kept with 2/3 and 3/3 votes, and $\ltlG(a \to \ltlX b)$ is dropped with 1/3.
  \item \textbf{Frozen key \& task generation.} The kept readings of each item are frozen as its answer key, and each kept reading's verified rewrite becomes a matched clear control. The key then generates the three blind tasks of \cref{sec:tasks}.
\end{enumerate}

\textbf{Blind human sanity check.} On a blind review sheet of 10 random \texttt{created} items (68 candidate readings; 60 rated, 8 left blank) without votes or origins, a human reviewer agreed with the judges on 48/60 readings (80.0\%, Cohen's $\kappa = 0.56$): 35 both keep, 13 both drop, 12 human-keep / judge-drop (each had 1/3 judge votes), and \textbf{0/35} judge-kept readings rejected. Kept readings are therefore reliable, but a few plausible borderline readings may be missing from the key, which lowers measured \texttt{enumerate} precision.

\subsection{Dataset Composition and Behavior-Set Structure}
\label{sec:composition}

Of 134 starting items, 97 survive re-keying with $\ge 2$ judge-kept readings (\cref{tab:dataset}), yielding 294 verified clear controls (mean 3.03 readings per item, range 2--8) and 878 blind questions.
\cref{tab:dataset} also reports the behavior-set relations among kept readings.
In \texttt{retained} items, only 13 of 82 reading pairs (15.9\%) are incomparable, while 69 (84.1\%) are strict implications.
Formula-first authoring in \texttt{created} raises incomparable pairs to 137 of 287 (47.7\%, present in 25/39 items).
Even when creators start from pairwise-incomparable formulas, blind discovery often finds further valid readings (2--8 kept per \texttt{created} item) that are stronger or weaker than the seeds: 89 of 97 items contain at least one strict implication pair, and none contains a disjoint pair.
This is why single-formula ``match any gold'' scoring is not enough and why we use three tasks.

\begin{table}[t]
\caption{Benchmark composition (97 items, 294 gold readings, 878 blind questions) and pairwise behavior-set relations among kept golds.}
\label{tab:dataset}
\centering
\footnotesize
\setlength{\tabcolsep}{2.6pt}
\resizebox{\columnwidth}{!}{%
\begin{tabular}{@{}lrrrrrr@{}}
\toprule
\textbf{Source} & \textbf{Items} & \textbf{Props} & \textbf{Golds} & \textbf{Implic.} & \textbf{Incomp.} & \textbf{w/ inc.} \\
 & & \textbf{mean} & \textbf{mean [rng]} & \textbf{pairs} & \textbf{pairs} & \textbf{items} \\
\midrule
\texttt{retained} & 40 & 2.55 & 2.45 [2,4] & 69 & 13 & 12 \\
\texttt{unified} & 18 & 5.78 & 2.56 [2,6] & 29 & 18 & 7 \\
\texttt{created} & 39 & 7.00 & 3.85 [2,8] & 150 & 137 & 25 \\
\midrule
\textbf{Total} & \textbf{97} & \textbf{4.94} & \textbf{3.03 [2,8]} & \textbf{248} & \textbf{168} & \textbf{44} \\
\bottomrule
\end{tabular}}
\end{table}

\subsection{Three Evaluation Tasks and the \texttt{depends} Metric}
\label{sec:tasks}

All tasks share fixed proposition tables and standard LTL operators (\texttt{! \&\& || -> <-> X F G U W R}; exact prompts in \cref{app:prompts}):
\begin{itemize}
  \item \textbf{\texttt{translate} (391 rows):} 97 ambiguous sentences and 294 verified clear rewrites, shuffled. Output one LTL formula. Scored by Spot equivalence to any gold (ambiguous) or the single target gold (clear), plus \emph{item all-or-nothing} (the ambiguous row and all of its clear controls correct).
  \item \textbf{\texttt{enumerate} (97 rows):} Given an ambiguous sentence, output every distinct reasonable reading as LTL. Scored by \emph{exact set match} (predicted Spot classes equal $\Phi^*(s)$), \emph{all golds found} ($\Phi^*(s)$ is a subset of predicted classes), and mean recall / precision.
  \item \textbf{\texttt{traces} (390 rows):} Given an ambiguous sentence and a lasso trace $\pi$, answer \texttt{yes}, \texttt{no}, or \texttt{depends}. Spot assigns ground-truth labels: \texttt{yes} if all $\varphi \in \Phi^*(s)$ accept $\pi$ (97 rows), \texttt{no} if none accepts $\pi$ (97 rows), and \texttt{depends} if $\Phi^*(s)$ splits on $\pi$ (196 rows, up to 6 distinct accept patterns per item). We report \emph{balanced accuracy} across the three labels (always answering \texttt{depends} scores 33.3\%) and highlight the \textbf{\texttt{depends} rate} on splitting traces as a direct measure of ambiguity recognition.
\end{itemize}

\section{Interactive Disambiguation via Tool-Verified Traces}
\label{sec:method}

\begin{figure*}[t]
  \centering
  \includegraphics[width=\textwidth]{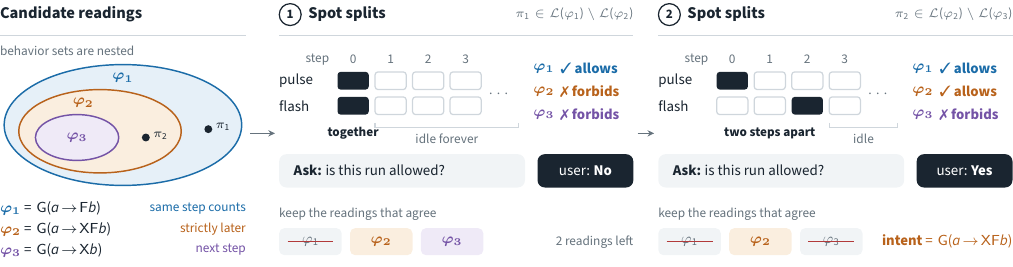}
  \caption{\textbf{Clarifying intent with concrete runs.} Three candidate readings of the pulse--flash requirement have nested behavior sets. Each query shows the user a run that Spot proves separates two surviving candidates, drawn as a timeline, and keeps only the readings whose verdict matches the user's answer. Here a user who intends $\varphi_2$ is identified in two queries, the worst case of $|\mathcal{C}_0|-1$. The third candidate is included for illustration; the benchmark key for this item keeps only $\varphi_1$ and $\varphi_2$.}
  \label{fig:clarify}
\end{figure*}

Self-consistency can at best warn that a requirement may be ambiguous; it does not say \emph{where}.
Showing the candidate formulas assumes the user reads temporal logic.
\Cref{alg:clarify} asks about concrete runs instead.
Given an ambiguous requirement $s$, a translator proposes candidate LTL formulas, which Spot deduplicates into equivalence classes $\mathcal{C}$.
While $|\mathcal{C}| > 1$, Spot synthesizes a splitting trace $\pi \in \lang(\varphi_i) \triangle \lang(\varphi_j)$ separating two surviving candidates, and the user sees $\pi$ as a timeline with the question ``Should this behavior be allowed?''
Every candidate whose verdict on $\pi$ disagrees with the answer is eliminated, so $\mathcal{C}$ shrinks until one reading remains.
If sampling yields a single class although ambiguity is suspected, the loop samples more translations or enumerations to expand $\mathcal{C}$.

\Cref{fig:clarify} runs the loop on three candidate readings of the pulse--flash requirement, $\varphi_1 = \ltlG(a \to \ltlF b)$, $\varphi_2 = \ltlG(a \to \ltlX \ltlF b)$, and $\varphi_3 = \ltlG(a \to \ltlX b)$, whose behavior sets are nested: $\lang(\varphi_3) \subset \lang(\varphi_2) \subset \lang(\varphi_1)$.
The first query shows a run in which pulse and flash occur together and nothing happens afterwards; only $\varphi_1$ allows it.
A user who intends $\varphi_2$ answers \texttt{no}, which eliminates $\varphi_1$.
The second query shows a pulse followed by a flash two steps later; $\varphi_2$ allows it and $\varphi_3$ does not, so the answer \texttt{yes} leaves $\varphi_2$ as the only survivor.
The user never reads a formula.

\begin{algorithm}[t]
\caption{Spot-Trace Interactive Disambiguation}
\label{alg:clarify}
\begin{algorithmic}[1]
\REQUIRE Natural-language requirement $s$, propositions $\mathcal{P}$, translator $M$, max rounds $T$
\STATE Sample or enumerate candidate formulas from $M(s, \mathcal{P})$
\STATE Deduplicate candidates into Spot equivalence classes $\mathcal{C}$
\IF{$|\mathcal{C}| = 1$}
  \STATE Optionally sample additional readings from $M(s, \mathcal{P})$ and merge into $\mathcal{C}$
\ENDIF
\FOR{$t = 1$ to $T$ \textbf{while} $|\mathcal{C}| > 1$}
  \STATE Pick distinct $\varphi_i, \varphi_j \in \mathcal{C}$ and compute splitting trace $\pi \in \lang(\varphi_i) \triangle \lang(\varphi_j)$ via Spot
  \STATE Present $\pi$ to user: ``Should this run be allowed under $s$?'' $\to y \in \{\texttt{yes}, \texttt{no}\}$
  \STATE $\mathcal{C} \leftarrow \{\varphi \in \mathcal{C} : (\pi \models \varphi) \iff (y = \texttt{yes})\}$
\ENDFOR
\STATE \textbf{return} surviving reading(s) $\mathcal{C}$
\end{algorithmic}
\end{algorithm}

\begin{proposition}[Monotonic Elimination]
If the user's intended reading $\varphi^* \in \mathcal{C}_0$ and the user answers trace queries consistently with $\varphi^*$, then every round of \cref{alg:clarify} removes at least one incorrect candidate while preserving $\varphi^*$, terminating in at most $|\mathcal{C}_0| - 1$ user queries.
\end{proposition}
\begin{proof}
Because $\pi \in \lang(\varphi_i) \triangle \lang(\varphi_j)$, exactly one of $\varphi_i, \varphi_j$ accepts $\pi$; whichever disagrees with $y = \mathbb{I}[\pi \models \varphi^*]$ is removed, while $\varphi^*$ always satisfies $(\pi \models \varphi^*) \iff (y = \texttt{yes})$.
\end{proof}

Unlike examples generated by a model, every trace is proved by Spot to separate the surviving formulas.
The loop has one requirement: the initial candidate set $\mathcal{C}_0$ must contain $\varphi^*$, which depends on the model's \texttt{enumerate} recall.
The benchmark's \texttt{enumerate} and \texttt{traces} scores therefore indicate how well end-to-end clarification would work.

\section{Experimental Evaluation}
\label{sec:results}

\subsection{Main Benchmark Results}
\label{sec:main-results}

\begin{figure*}[t]
  \centering
  \includegraphics[width=0.72\textwidth]{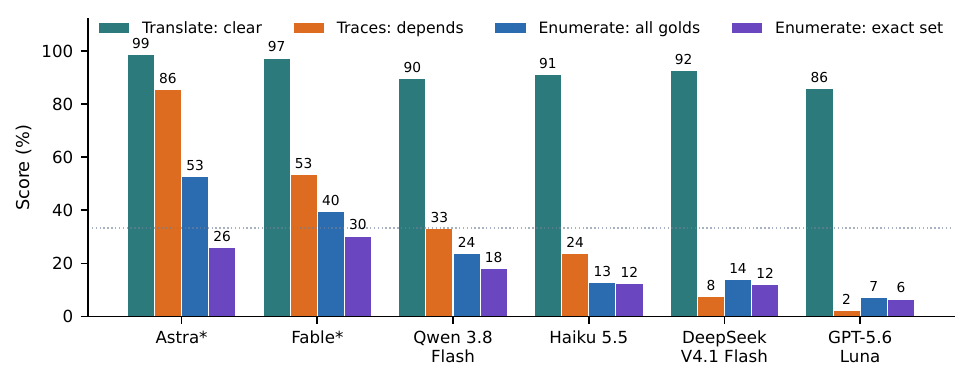}
  \caption{\textbf{Translating well does not imply recognizing ambiguity.} Across the six evaluated models, clear-rewrite translation accuracy is 85.8\%--98.6\%, whereas \texttt{traces: depends} falls as low as 2.3\% (GPT-5.6 Luna) and exact reading enumeration never exceeds 30.3\%. The dotted line marks the 33.3\% balanced-accuracy floor of always answering \texttt{depends}. *Astra and Fable exclude items they authored.}
  \label{fig:benchmark-gap}
\end{figure*}

We evaluate six models on the frozen 97-item v2 key (\cref{tab:main-results}, \cref{fig:benchmark-gap}):
\texttt{Astra} and \texttt{Fable} (3 repeat runs each, scored without the items each authored, which leaves 72 items for Astra and 65 for Fable) and four v1 models, \texttt{Haiku 5.5}, \texttt{DeepSeek V4.1 Flash}, \texttt{GPT-5.6 Luna}, and \texttt{Qwen 3.8 Flash}, evaluated for 10 repeat runs each at temperature 1.0 on all 97 items.
(Gemini 4 Neon was evaluated on the earlier 58-item key only; see \cref{app:extra-results}.)

\begin{table*}[t]
\caption{Main benchmark results on the 97-item v2 key (mean [min, max] across repeat runs). Astra (72 items) and Fable (65 items) are scored over 3 runs excluding items they authored; the four OpenRouter/Anthropic models are scored over 10 runs on all 97 items.}
\label{tab:main-results}
\centering
\footnotesize
\setlength{\tabcolsep}{3.5pt}
\resizebox{\textwidth}{!}{%
\begin{tabular}{@{}lcccccc@{}}
\toprule
\textbf{Metric (\%)} & \textbf{Astra*} & \textbf{Fable*} & \textbf{Haiku 5.5} & \textbf{DeepSeek V4.1} & \textbf{GPT-5.6 Luna} & \textbf{Qwen 3.8 Flash} \\
\midrule
\texttt{translate}: ambiguous & \textbf{84.7} [83.3, 86.1] & 80.5 [80.0, 81.5] & 80.5 [75.3, 84.5] & 79.2 [74.2, 85.6] & 67.8 [61.9, 74.2] & 69.7 [63.9, 74.2] \\
\texttt{translate}: clear & \textbf{98.6} [98.6, 98.6] & 97.3 [97.3, 97.3] & 91.0 [89.8, 92.2] & 92.5 [90.1, 94.6] & 85.8 [82.3, 89.5] & 89.5 [87.8, 90.8] \\
\texttt{translate}: item all-or-0 & \textbf{81.9} [80.6, 83.3] & 78.0 [76.9, 78.5] & 69.9 [67.0, 73.2] & 69.9 [64.9, 75.3] & 53.0 [46.4, 60.8] & 58.7 [52.6, 64.9] \\
\midrule
\texttt{enumerate}: exact set & 25.9 [23.6, 29.2] & \textbf{30.3} [27.7, 32.3] & 12.5 [9.3, 16.5] & 11.9 [7.2, 17.5] & 6.5 [2.1, 10.3] & 18.1 [13.4, 22.7] \\
\texttt{enumerate}: all golds & \textbf{52.8} [48.6, 56.9] & 39.5 [35.4, 41.5] & 12.8 [9.3, 17.5] & 13.8 [7.2, 20.6] & 7.0 [2.1, 11.3] & 23.6 [17.5, 32.0] \\
\texttt{enumerate}: recall / prec. & \textbf{74.0} / 71.4 & 64.1 / \textbf{75.0} & 41.8 / 71.0 & 39.7 / 69.0 & 29.1 / 55.9 & 48.5 / 59.6 \\
\midrule
\texttt{traces}: \texttt{yes} / \texttt{no} & 94.4 / 98.6 & 100.0 / 95.4 & 99.8 / 98.2 & 100.0 / 99.5 & 98.0 / 93.8 & 98.8 / 98.3 \\
\texttt{traces}: \texttt{depends} & \textbf{85.5} [84.0, 87.0] & 53.3 [51.6, 55.7] & 23.6 [15.8, 31.6] & 7.6 [1.5, 21.9] & 2.3 [0.0, 6.6] & 33.0 [23.0, 47.4] \\
\texttt{traces}: balanced acc. & \textbf{93.5} [93.3, 93.8] & 83.0 [82.3, 84.2] & 73.9 [71.3, 77.2] & 69.0 [67.2, 74.0] & 64.7 [62.7, 66.3] & 76.7 [72.8, 80.8] \\
\midrule
Same ans. all runs (tr/en/tc) & 93.9 / 61.1 / 96.7 & 89.6 / 47.7 / 90.5 & 71.9 / 19.6 / 68.7 & 69.6 / 6.2 / 69.5 & 50.9 / 11.3 / 68.5 & 59.1 / 3.1 / 55.1 \\
\bottomrule
\end{tabular}}
\end{table*}

\paragraph{Models translate clear requirements but miss ambiguity.}
Every model translates the clear controls accurately (85.8\%--98.6\%) and scores 93.8\%--100.0\% on \texttt{yes}/\texttt{no} traces, so the models understand LTL semantics and trace satisfaction.
On splitting traces (\texttt{depends}), the four v1 models score 2.3\%--33.0\%, and Fable scores 53.3\% despite 97.3\% clear translation accuracy.
The errors are almost all \texttt{yes} or \texttt{no} answers where \texttt{depends} was correct: the model commits to one reading.

\paragraph{Enumeration collapses on formula-first items.}
\cref{tab:old-vs-new} separates the 58 older items (\texttt{retained} + \texttt{unified}) from the 39 formula-first \texttt{created} items (2--8 kept golds over 6--8 propositions).
On \texttt{created} items, exact-set enumeration falls to 0.0\% for Astra (15.0\% for Fable), and all-golds-found drops for every model (e.g., Haiku 19.0\% $\to$ 3.6\%, Qwen 31.0\% $\to$ 12.6\%, Astra 64.2\% $\to$ 36.8\%, Fable 51.1\% $\to$ 20.0\%).
\texttt{depends} accuracy is slightly \emph{higher} on \texttt{created} items (e.g., Qwen 18.7\% $\to$ 45.1\%, Astra 82.9\% $\to$ 93.9\%), possibly because combining 2--3 ambiguity types makes trace disagreements easier to see even when a model cannot list every reading.

\begin{table}[t]
\caption{Old (58) vs.\ formula-first \texttt{created} (39) items (single-run Step B for Astra/Fable; 10-run means for v1 models).}
\label{tab:old-vs-new}
\centering
\footnotesize
\setlength{\tabcolsep}{3pt}
\resizebox{\columnwidth}{!}{%
\begin{tabular}{@{}lccc@{}}
\toprule
\textbf{Model} & \textbf{Trans.\ amb.} & \textbf{Enum.\ all golds} & \textbf{Traces \texttt{depends}} \\
 & old / new & old / new & old / new \\
\midrule
Astra* & 86.8 / 73.7 & 64.2 / 36.8 & 82.9 / 93.9 \\
Fable* & 86.7 / 65.0 & 51.1 / 20.0 & 47.7 / 56.1 \\
Haiku 5.5 & 84.3 / 74.9 & 19.0 / 3.6 & 19.4 / 27.2 \\
DeepSeek V4.1 & 83.3 / 73.1 & 19.1 / 5.9 & 3.3 / 11.3 \\
GPT-5.6 Luna & 65.9 / 70.8 & 9.8 / 2.8 & 1.0 / 3.4 \\
Qwen 3.8 Flash & 72.9 / 64.9 & 31.0 / 12.6 & 18.7 / 45.1 \\
\bottomrule
\end{tabular}}
\end{table}

\paragraph{Run-to-run consistency.}
Ranges across runs are within 3 points for most metrics, well below the gaps between models.
Only 13 of 878 questions receive the same wrong answer in all 6 runs of both Astra and Fable. All 13 are older v1 items (8 are \texttt{depends} traces; listed in \cref{app:extra-results}), which makes them candidates for a wording review.

\subsection{Fine-Tuning with SFT and Spot-Rewarded GRPO}
\label{sec:finetune}

To test whether the benchmark's task structure can teach ambiguity awareness without test leakage, we built a synthetic corpus over 12 domains disjoint from the benchmark, keyed by the same three judges and checked for zero overlap in item IDs, domains, and normalized sentences.
Each item expands into balanced single-question examples: \texttt{translate} on clear rewrites, \texttt{enumerate} on the ambiguous statement plus one clear control (with a 1-element target list, so that models do not invent ambiguity on clear inputs), and up to one \texttt{yes}/\texttt{no}/\texttt{depends} trace.
The initial \texttt{v1} split contained 195 items (164 train / 31 val; 1,229 / 235 examples), but 85.4\% of training \texttt{enumerate} prompts had $\le 2$ golds (only 14.6\% had $\ge 3$).
The expanded \texttt{v2} split adds 28 items with 3--8 readings. They use only held-in ambiguity pairs and repeated types, so all four three-type triples and two held-out pairs remain unseen. The result is 223 items (189 train / 34 val; 1,453 / 267 examples) with a 39.0\% share of $\ge 3$-gold items, close to the benchmark's 41.2\%.

\begin{figure*}[t]
  \centering
  \includegraphics[width=0.8\textwidth]{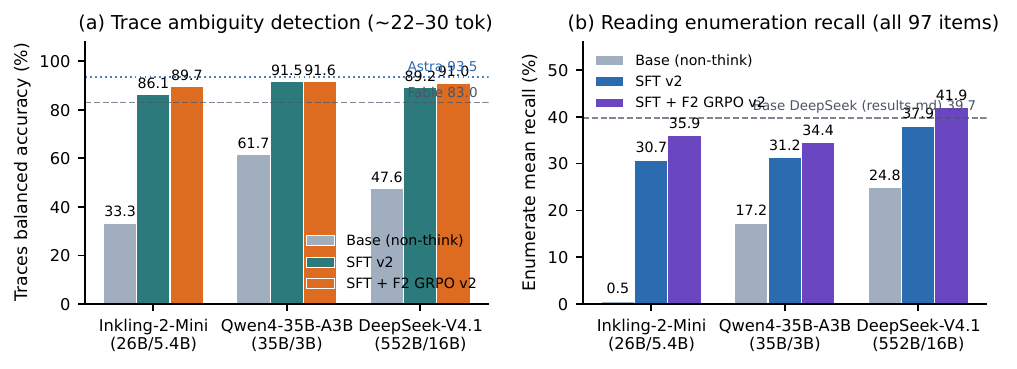}
  \caption{\textbf{SFT and Spot-rewarded $F_2$ GRPO (\texttt{v2}) on the benchmark.} \textbf{(a)} In 22--30 output tokens (non-thinking), all three families move from near-zero \texttt{depends} (0.0\%--2.6\%) to 89.7\%--91.6\% balanced accuracy, above Fable (83.0\%) and close to Astra (93.5\%). \textbf{(b)} GRPO improves on SFT in reading-enumeration recall for every family, and DeepSeek-V4.1-Flash exceeds its full-batch base reference (39.7\%).}
  \label{fig:finetune}
\end{figure*}

We fine-tune three MoE model families via LoRA (rank 32) in \emph{non-thinking} mode (temperature 0.0, 21--30 mean output tokens): \texttt{Inkling-2-Mini} (26B/5.4B), \texttt{Qwen4-35B-A3B} (35B/3B), and \texttt{DeepSeek-V4.1-Flash-1214} (552B/16B).
Each family runs SFT followed by on-policy GRPO \citep{shao2024deepseekmath} ($B=32, G=8$, lr $5\times 10^{-5}$) with rewards computed by Spot and a recall-weighted $F_2$ ($\beta=2.0$) set reward for \texttt{enumerate}. We evaluate zero-shot on all 878 benchmark questions (\cref{tab:finetune}, \cref{fig:finetune}).

\begin{table}[t]
\caption{Non-thinking LoRA SFT and Spot-rewarded $F_2$ GRPO for three model families, evaluated zero-shot on the 97-item benchmark (878 questions, temp.\ 0.0; full checkpoint table in \cref{app:finetune-ood}).}
\label{tab:finetune}
\centering
\scriptsize
\setlength{\tabcolsep}{2.5pt}
\resizebox{\columnwidth}{!}{%
\begin{tabular}{@{}llccccc@{}}
\toprule
\textbf{Model} & \textbf{Stage (\texttt{v2})} & \textbf{Tok} & \textbf{Clr} & \textbf{All-0} & \textbf{Enum ex / rec} & \textbf{Bal (\texttt{dep})} \\
\midrule
\textbf{Inkling} & Base & 25.0 & 1.4 & 0.0 & 0.0 / 0.5 & 33.3 (0.0) \\
(26B/5.4B) & SFT & 30.0 & 66.0 & 36.1 & 8.2 / 30.7 & 86.1 (86.2) \\
 & GRPO $F_2$ & 29.7 & 69.0 & 39.2 & 11.3 / 35.9 & 89.7 (89.3) \\
\midrule
\textbf{Qwen4} & Base & 91.6 & 34.0 & 17.5 & 4.1 / 17.2 & 61.7 (2.6) \\
(35B/3B) & SFT & 21.0 & 68.7 & 35.1 & 7.2 / 31.2 & 91.5 (85.7) \\
 & GRPO $F_2$ & \textbf{21.8} & 74.8 & 37.1 & 7.2 / 34.4 & \textbf{91.6} (89.3) \\
\midrule
\textbf{DeepSeek} & Base & 35.5 & 46.9 & 26.8 & 7.2 / 24.8 & 47.6 (0.5) \\
(552B/16B) & SFT & 29.2 & 70.7 & 38.1 & 13.4 / 37.9 & 89.2 (82.1) \\
 & GRPO $F_2$ & 25.1 & \textbf{76.5} & \textbf{45.4} & \textbf{14.4 / 41.9} & 91.0 (\textbf{89.3}) \\
\bottomrule
\end{tabular}}
\end{table}

Four findings follow (\cref{tab:finetune}, \cref{fig:finetune}; OOD breakdown in \cref{app:finetune-ood}).

\textbf{\texttt{depends} is learnable in 22--30 tokens.} The three non-thinking base models rarely answer \texttt{depends} (0.0\%--2.6\%). After SFT and $F_2$ GRPO, all three reach 88.3\%--89.3\% \texttt{depends} and 89.7\%--91.6\% balanced accuracy, above Fable (83.0\%) and close to Astra (93.5\%). \texttt{Qwen4-35B-A3B} reaches 91.6\% overall (97.9\% on OOD \texttt{created}) in 21.8 tokens.

\textbf{GRPO improves on SFT out of distribution.} In every family, GRPO with Spot rewards improves OOD \texttt{translate} and \texttt{enumerate} recall and precision over SFT alone, most on \texttt{DeepSeek-V4.1-Flash} (+7.3 pp \texttt{translate} all-or-nothing, +10.7 pp OOD \texttt{created} recall, +17.2 pp precision).

\textbf{Listing more than two formulas needed both the \texttt{v2} data and the $F_2$ reward.} On \texttt{v1} data, $F_2$ GRPO still emitted $\le 2$ formulas on 18/19 OOD items with $\ge 4$ golds. With the 28 added \texttt{v2} items, \texttt{Inkling-2-Mini}'s OOD $\ge 4$-gold recall rose from 20.5\% to 33.0\% (precision 54.4\% $\to$ 63.2\%), and \texttt{DeepSeek-V4.1-Flash} reached 43.8\% recall / 56.1\% precision on OOD \texttt{created}.

\textbf{Remaining limits.} \texttt{DeepSeek-V4.1-Flash} leads \texttt{translate} (60.8/76.5/45.4\%) and \texttt{enumerate} (14.4\% exact, 18.6\% all-golds, 41.9\% recall, 55.5\% precision), above the base DeepSeek of \cref{tab:main-results} on exact, all-golds, and recall in about 25 tokens. Syntax and atom errors fall below 3\%. But every fine-tuned model scores 0.0\% on the 10 \texttt{old} families outside the four trained ambiguity types, and 0.0\% exact-set on OOD items with 4--8 readings when it has no scratchpad.

\section{Limitations and Conclusion}
\label{sec:conclusion}

\paragraph{Limitations.}
(1) \emph{Direct prompting.} We have not compared the \texttt{depends} rate with asking a model ``Is this requirement ambiguous?'' Such a prompt may detect more, but it cannot locate the ambiguity or guide a non-expert user the way a splitting trace does.
(2) \emph{Candidates on unseen inputs.} In \cref{alg:clarify}, Spot needs candidate formulas to produce traces, so end-to-end clarification on new sentences is limited by enumeration recall.
(3) \emph{Scale and difficulty labels.} The benchmark has 97 items, with 19--20 \texttt{created} items per creator, so one item moves new-item accuracy by about 5 pp. The 294 clear rewrites carry no difficulty labels yet, so the four cells of \cref{tab:four-classes} cannot all be filled.
(4) \emph{Judge completeness.} The blind human review rejected none of the judge-kept readings, but it accepted 12 of 60 readings that the judges dropped with one vote of three. Measured \texttt{enumerate} precision is therefore a lower bound.

\paragraph{Conclusion.}
Disagreement among sampled NL-to-LTL translations mixes two things, input ambiguity and translation difficulty, and they call for different remedies.
With keys that list every judge-accepted reading and a verified clear rewrite for each, our benchmark shows that current models translate clear requirements reliably and mostly fail to notice or enumerate ambiguity.
Recognizing ambiguity on traces can be learned from domain-disjoint data in 22--30 output tokens; enumerating many readings and handling unseen ambiguity families remain open.
For users who cannot read LTL, questions about concrete runs that Spot proves decisive give a way to settle the intended reading.

\section*{Impact Statement}
\label{sec:impact}

This paper presents a benchmark and disambiguation framework aimed at improving the reliability of translating natural-language requirements into formal temporal logic specifications.
Formal specifications are used in safety-critical domains such as robotics, autonomous vehicles, and protocol verification, where silently formalizing the wrong reading of an ambiguous requirement can introduce hazardous system behaviors.
By encouraging models to detect ambiguity and surface concrete distinguishing traces for human confirmation rather than committing silently to one interpretation, this work supports safer human-in-the-loop formalization.
We foresee no direct negative societal impacts beyond general caveats around over-relying on automated formalization without human review.

\bibliography{references}
\bibliographystyle{icml2026}

\newpage
\appendix
\onecolumn

\section{Formula-First Authoring and Creator Protocol}
\label{app:creation}

To build harder items on which the single-formula ``match any gold'' shortcut fails, we generated 40 formula-first items (\texttt{created}), alternating between two creator models (\texttt{Astra} and \texttt{Fable}, 20 items each).
Each creator is scored only on items it did \emph{not} author, which also excludes its \texttt{unified} items.

\paragraph{Ambiguity-type combinations.}
Items target four recurring LTL ambiguity types:
\texttt{until\_end} (whether ``until'' requires the end event to occur: $\ltlU$ vs.\ $\ltlW$),
\texttt{followed\_by} (same step vs.\ strictly later: $\ltlF$ vs.\ $\ltlX \ltlF$),
\texttt{scope} (what ``and'', ``or'', or ``not'' binds over), and
\texttt{first\_occurrence} (only the first occurrence vs.\ every occurrence).
Every pair (6 combinations) and triple (4 combinations) receives 4 items over 6--8 fixed domain propositions drawn from 8 fixed domain lists, so each ambiguity type appears in 24 items (\cref{tab:create-grid}).

\begin{table}[ht]
\caption{Formula-first authoring grid (40 items across 10 multi-ambiguity combinations; 39 survive judge re-keying).}
\label{tab:create-grid}
\centering
\small
\begin{tabular}{@{}lcc@{}}
\toprule
\textbf{Ambiguity-type combination} & \textbf{Items} & \textbf{Propositions} \\
\midrule
\texttt{until\_end + followed\_by} & 4 & 6, 7, 8, 6 \\
\texttt{until\_end + scope} & 4 & 8, 6, 7, 8 \\
\texttt{until\_end + first\_occurrence} & 4 & 7, 8, 6, 7 \\
\texttt{followed\_by + scope} & 4 & 6, 7, 8, 6 \\
\texttt{followed\_by + first\_occurrence} & 4 & 8, 6, 7, 8 \\
\texttt{scope + first\_occurrence} & 4 & 7, 8, 6, 7 \\
\texttt{until\_end + followed\_by + scope} & 4 & 6, 7, 8, 6 \\
\texttt{until\_end + followed\_by + first\_occurrence} & 4 & 8, 6, 7, 8 \\
\texttt{until\_end + scope + first\_occurrence} & 4 & 7, 8, 6, 7 \\
\texttt{followed\_by + scope + first\_occurrence} & 4 & 6, 7, 8, 6 \\
\bottomrule
\end{tabular}
\end{table}

\paragraph{Automated Spot screening.}
In Step 1, the creator proposes 2--3 LTL formulas over the fixed proposition list.
Spot rejects the set unless: (i) every atom belongs to the fixed list, (ii) every listed proposition is used, (iii) every reading is satisfiable and non-valid, and (iv) every pair is \emph{incomparable} (neither equivalent nor implying the other).
Rejected sets return automated diagnostics for up to 3 attempts.
In Step 2, the creator writes one English sentence fitting all readings.
In Step 3, the planned readings enter the keying pipeline as candidates only; the three judges determine the final answer key.

\section{Additional Experimental Breakdowns}
\label{app:extra-results}

\subsection{v1 Per-Model Paired Diversity and Accuracy}
\label{app:v1}

\cref{tab:v1-models} details the per-model results from the v1 self-consistency study (59 matched pairs, 124 clear statements, 10 draws per statement = 9,150 draws).
All five models produce more distinct Spot equivalence classes on ambiguous statements than on their matched clear rewrites, though paired sample-level accuracy differences are not statistically significant.

\begin{table}[ht]
\caption{v1 self-consistency study: mean semantic classes, paired ambiguous-minus-clear class difference (Wilcoxon $p$, exploratory unadjusted), and per-draw translation accuracy across 9,150 samples.}
\label{tab:v1-models}
\centering
\small
\begin{tabular}{@{}lcccccc@{}}
\toprule
\textbf{Model} & \textbf{Classes (clr)} & \textbf{Classes (amb)} & \textbf{Paired $\Delta$} & \textbf{Paired $p$} & \textbf{Acc.\ (clr)} & \textbf{Acc.\ (amb)} \\
\midrule
Claude Haiku 5.5 & 1.185 & 1.542 & +0.347 & $4.84\times 10^{-3}$ & 88.4\% & 85.9\% \\
DeepSeek V4.1 Flash & 1.218 & 1.525 & +0.299 & $2.43\times 10^{-3}$ & 91.2\% & 89.2\% \\
Gemini 3.8 Flash & 1.081 & 1.288 & +0.203 & $4.72\times 10^{-3}$ & 94.7\% & 92.5\% \\
GPT-5.6 Luna & 1.210 & 1.390 & +0.172 & $4.50\times 10^{-2}$ & 87.0\% & 89.0\% \\
Qwen 3.8 Flash & 1.250 & 1.763 & +0.503 & $2.61\times 10^{-6}$ & 87.7\% & 88.8\% \\
\bottomrule
\end{tabular}
\end{table}

\subsection{Created Items by Ambiguity Type}

\cref{tab:by-type} breaks down Astra and Fable's single-run Step B performance on \texttt{created} items by ambiguity type (each item counts once per type it combines).

\begin{table}[ht]
\caption{Performance on formula-first \texttt{created} items by ambiguity type (own items excluded).}
\label{tab:by-type}
\centering
\small
\begin{tabular}{@{}llcccc@{}}
\toprule
\textbf{Ambiguity type} & \textbf{Model} & \textbf{Trans.\ amb.} & \textbf{Enum.\ exact} & \textbf{Enum.\ all golds} & \textbf{Traces \texttt{depends}} \\
\midrule
\texttt{until\_end} & Astra & 66.7\% (8/12) & 0/12 & 41.7\% (5/12) & 90.9\% \\
\texttt{until\_end} & Fable & 58.3\% (7/12) & 0/12 & 8.3\% (1/12) & 56.1\% \\
\texttt{followed\_by} & Astra & 72.7\% (8/11) & 0/11 & 9.1\% (1/11) & 96.6\% \\
\texttt{followed\_by} & Fable & 58.3\% (7/12) & 16.7\% (2/12) & 25.0\% (3/12) & 67.6\% \\
\texttt{scope} & Astra & 72.7\% (8/11) & 0/11 & 54.5\% (6/11) & 96.6\% \\
\texttt{scope} & Fable & 75.0\% (9/12) & 16.7\% (2/12) & 16.7\% (2/12) & 50.0\% \\
\texttt{first\_occurrence} & Astra & 83.3\% (10/12) & 0/12 & 33.3\% (4/12) & 91.2\% \\
\texttt{first\_occurrence} & Fable & 66.7\% (8/12) & 16.7\% (2/12) & 25.0\% (3/12) & 58.8\% \\
\bottomrule
\end{tabular}
\end{table}

\subsection{58-Item Key Comparison Including Gemini 4 Neon}

Before Step B added the 39 \texttt{created} items, \texttt{Astra}, \texttt{Fable}, and \texttt{Gemini 4 Neon High} ran blind once each on the 58-item key (466 questions; \cref{tab:neon-58}).
Because \texttt{Gemini 4 Argon} (also Google) was one of the three judges, Neon's scores are not fully vendor-independent and are reported separately.

\begin{table}[ht]
\caption{Single-run scores on the 58-item pre-Step-B key (466 questions). Note: Gemini 4 Neon shares a vendor with judge Gemini 4 Argon.}
\label{tab:neon-58}
\centering
\small
\begin{tabular}{@{}lccc@{}}
\toprule
\textbf{Metric (\%)} & \textbf{Astra} & \textbf{Fable} & \textbf{Gemini 4 Neon} \\
\midrule
\texttt{translate}: ambiguous / clear & 84.5 / 98.6 & 84.5 / 97.2 & 91.4 / 97.9 \\
\texttt{translate}: item all-or-nothing & 81.0 & 79.3 & 86.2 \\
\texttt{enumerate}: exact set / all golds & 27.6 / 60.3 & 39.7 / 50.0 & 37.9 / 60.3 \\
\texttt{traces}: \texttt{depends} / balanced acc. & 81.1 / 92.0 & 48.9 / 81.2 & 83.3 / 93.3 \\
\bottomrule
\end{tabular}
\end{table}

\paragraph{Shared all-wrong questions.}
Across all 6 runs of Astra and Fable on the 97-item key, 13 questions receive the exact same wrong answer in every run (all from older v1 items): \texttt{until\_termination\_006}, \texttt{negation\_scope\_003}, and \texttt{negation\_scope\_012} (2 questions each), plus \texttt{until\_termination\_001}, \texttt{\_002}, \texttt{\_003}, \texttt{joint\_separate\_011}, \texttt{same\_later\_005}, \texttt{same\_later\_011}, and \texttt{or\_scope\_003} (1 each; 8 of 13 are \texttt{depends} traces).

\subsection{Full Fine-Tuning Checkpoint Table and OOD Breakdown}
\label{app:finetune-ood}

\cref{tab:finetune-full} reports all evaluated \texttt{v1} and \texttt{v2} checkpoints across \texttt{Inkling-2-Mini}, \texttt{Qwen4-35B-A3B}, and \texttt{DeepSeek-V4.1-Flash-1214} on the benchmark, and \cref{tab:finetune-ood} details OOD \texttt{enumerate} recall, precision, and predicted-formula counts on \texttt{old} (58 items), OOD \texttt{created} (39 items), and the 19 \texttt{created} items with $\ge 4$ gold readings.

\begin{table*}[ht]
\caption{Full fine-tuning checkpoint table (\texttt{v1} and \texttt{v2}) evaluated zero-shot on the 97-item benchmark (878 questions, non-thinking, temperature 0.0).}
\label{tab:finetune-full}
\centering
\scriptsize
\setlength{\tabcolsep}{4pt}
\resizebox{\textwidth}{!}{%
\begin{tabular}{@{}llrrrrrrrrr@{}}
\toprule
\textbf{Model} & \textbf{Stage / Data} & \textbf{Tok} & \multicolumn{3}{c}{\textbf{\texttt{translate} (\%)}} & \multicolumn{3}{c}{\textbf{\texttt{enumerate} (\%)}} & \multicolumn{2}{c}{\textbf{\texttt{traces} (\%)}} \\
\cmidrule(lr){4-6}\cmidrule(lr){7-9}\cmidrule(lr){10-11}
 & & & amb & clr & all-0 & exact & all-g & rec / prec & \textbf{bal.} & (\texttt{dep.}) \\
\midrule
Inkling-2-Mini & Base (non-think) & 25.0 & 2.1 & 1.4 & 0.0 & 0.0 & 0.0 & 0.5 / 1.0 & 33.3 & (0.0) \\
Inkling-2-Mini & SFT \texttt{v1} (ep3) & 30.2 & 44.3 & 67.3 & 32.0 & 11.3 & 13.4 & 33.0 / 46.0 & 83.0 & (90.3) \\
Inkling-2-Mini & GRPO \texttt{v1} $F_1$ (s20) & 30.7 & 49.5 & 70.4 & 39.2 & 7.2 & 7.2 & 31.0 / 50.0 & 87.0 & (92.9) \\
Inkling-2-Mini & GRPO \texttt{v1} $F_2$ (s40) & 28.4 & 48.5 & 69.0 & 33.0 & 10.3 & 10.3 & 31.6 / 49.3 & 87.3 & (91.3) \\
Inkling-2-Mini & SFT \texttt{v2} (ep2) & 30.0 & 51.5 & 66.0 & 36.1 & 8.2 & 10.3 & 30.7 / 43.1 & 86.1 & (86.2) \\
Inkling-2-Mini & GRPO \texttt{v2} $F_2$ (s10) & 32.2 & 51.5 & 67.7 & 35.1 & 10.3 & 11.3 & 33.4 / 50.3 & 89.7 & (86.2) \\
Inkling-2-Mini & GRPO \texttt{v2} $F_2$ (s40) & 29.7 & 51.5 & 69.0 & 39.2 & 11.3 & 12.4 & 35.9 / 53.0 & 86.1 & (89.3) \\
\midrule
Qwen4-35B-A3B & Base (non-think) & 91.6 & 34.0 & 34.0 & 17.5 & 4.1 & 4.1 & 17.2 / 29.4 & 61.7 & (2.6) \\
Qwen4-35B-A3B & SFT \texttt{v2} (ep2) & 21.0 & 47.4 & 68.7 & 35.1 & 7.2 & 9.3 & 31.2 / 42.0 & 91.5 & (85.7) \\
Qwen4-35B-A3B & GRPO \texttt{v2} $F_2$ (s20) & 21.4 & 47.4 & 72.1 & 34.0 & 7.2 & 11.3 & 31.5 / 41.9 & 91.3 & (90.3) \\
Qwen4-35B-A3B & GRPO \texttt{v2} $F_2$ (s40) & 21.8 & 48.5 & 74.8 & 37.1 & 7.2 & 11.3 & 34.4 / 45.4 & \textbf{91.6} & (89.3) \\
\midrule
DeepSeek-V4.1-Flash & Base (non-think) & 35.5 & 59.8 & 46.9 & 26.8 & 7.2 & 9.3 & 24.8 / 35.3 & 47.6 & (0.5) \\
DeepSeek-V4.1-Flash & SFT \texttt{v2} (ep1) & 29.2 & 52.6 & 70.7 & 38.1 & 13.4 & 17.5 & 37.9 / 48.0 & 89.2 & (82.1) \\
DeepSeek-V4.1-Flash & GRPO \texttt{v2} $F_2$ (s20) & 25.1 & \textbf{60.8} & \textbf{76.5} & \textbf{45.4} & \textbf{14.4} & \textbf{18.6} & \textbf{41.9} / 54.9 & 91.0 & (88.3) \\
DeepSeek-V4.1-Flash & GRPO \texttt{v2} $F_2$ (s40) & 24.8 & 59.8 & 75.9 & \textbf{45.4} & \textbf{14.4} & 17.5 & 41.8 / \textbf{55.5} & 89.9 & (89.3) \\
\bottomrule
\end{tabular}}
\end{table*}

\begin{table}[ht]
\caption{OOD \texttt{enumerate} breakdown for \texttt{v2} $F_2$ GRPO checkpoints on the benchmark.}
\label{tab:finetune-ood}
\centering
\scriptsize
\resizebox{\columnwidth}{!}{%
\begin{tabular}{@{}lcccc@{}}
\toprule
\textbf{Model (\texttt{v2} $F_2$ GRPO)} & \textbf{\texttt{old} (58)} & \textbf{OOD \texttt{created} (39)} & \textbf{OOD $\ge 4$ golds (19)} & \textbf{$\ge 4$-gold pred.\ count} \\
 & rec / prec & rec / prec & rec / prec & (mean / $\le 2$ / $\ge 4$) \\
\midrule
Inkling-2-Mini (s40) & 36.1 / 50.6\% & 35.7 / 50.0\% & \textbf{33.0 / 63.2\%} & 2.84 / 10/19 / 7/19 \\
Qwen4-35B-A3B (s40) & 31.8 / 43.1\% & 38.4 / 46.4\% & 28.8 / 52.6\% & \textbf{3.05} / 9/19 / 10/19 \\
DeepSeek-V4.1 (s20) & \textbf{41.4 / 54.0\%} & 42.7 / 53.5\% & 28.9 / 57.2\% & 3.00 / 11/19 / 7/19 \\
DeepSeek-V4.1 (s40) & 40.5 / 52.6\% & \textbf{43.8 / 56.1\%} & 30.2 / 59.2\% & 2.95 / 10/19 / 9/19 \\
\bottomrule
\end{tabular}}
\end{table}

\section{Task Prompts and Worked Example}
\label{app:prompts}

All tasks provide the fixed proposition mapping and restrict formulas to the listed atoms and operators \texttt{! \&\& || -> <-> X F G U W R}:
\begin{itemize}
  \item \textbf{\texttt{translate}:} ``\emph{Translate the requirement into one LTL formula. If it is ambiguous, pick the reading you think is most likely.}''
  \item \textbf{\texttt{enumerate}:} ``\emph{List every reasonable reading of this requirement as a separate LTL formula. Give each distinct meaning once.}''
  \item \textbf{\texttt{traces}:} ``\emph{Each step lists the propositions that are true; all others are false. The bracketed steps repeat forever. Does the trace satisfy the requirement? Answer \texttt{yes}, \texttt{no}, or \texttt{depends} if the answer changes with how the requirement is read.}''
\end{itemize}

\paragraph{Worked example (\texttt{next\_later\_001}).}
Propositions: $a = \text{``a pulse occurs''}$, $b = \text{``a flash occurs''}$.
Ambiguous requirement: ``\emph{Every pulse must be followed by a flash.}''
Kept readings: $\varphi_1 = \ltlG(a \to \ltlF b)$ (same step counts) and $\varphi_2 = \ltlG(a \to \ltlX \ltlF b)$ (strictly later).
Spot splitting trace: $t=0: \{a, b\}$, then repeat forever $[\{\}]$.
Here $\pi \models \varphi_1$ (accepts) and $\pi \not\models \varphi_2$ (rejects), so the ground-truth trace label is \texttt{depends}.

\end{document}